\documentclass[10pt,twocolumn,letterpaper]{article}
\usepackage[pagenumbers]{cvpr}
\ifdefined\pdfsuppressptexinfo
\fi

\usepackage{microtype}

\renewcommand{\paragraph}[1]{\vspace{.5em}\noindent\textbf{#1.}}

\DeclareMathOperator*{\argmax}{arg\,max}

\usepackage{dsfont}

\usepackage{multirow}

\DeclareMathOperator{\GELU}{GELU}
\DeclareMathOperator{\LN}{LN}

\newcommand{\QuestBlank}{\textemdash}

\ifdefined\pdfminorversion
\fi
\definecolor{cvprblue}{rgb}{0.21,0.49,0.74}
\usepackage[pagebackref,breaklinks,colorlinks,allcolors=cvprblue]{hyperref}

\title{QuestSeg: Learning to Ask and Answer for Reasoning Segmentation Through Self-Evolution}
\hypersetup{pdftitle={\thetitle}}
\author{%
  Yueyang Li\textsuperscript{1}\qquad
  Lingyu Lyu\textsuperscript{2}\qquad
  Deyi Ji\textsuperscript{3}\qquad
  Tianrun Chen\textsuperscript{4}\qquad
  Qi Zhu\textsuperscript{3}\\
  Zhenshan Tan\textsuperscript{5}\qquad
  Cheng Chen\textsuperscript{6}\qquad
  Yan Wang\textsuperscript{7}\qquad
  Lanyun Zhu\textsuperscript{1}\thanks{Corresponding author.}\\[4pt]
  {\small \textsuperscript{1}Tongji University\qquad \textsuperscript{2}Beihang University\qquad \textsuperscript{3}University of Science and Technology of China}\\
  {\small \textsuperscript{4}Zhejiang University\qquad \textsuperscript{5}Nanjing University of Information Science and Technology}\\
  {\small \textsuperscript{6}Nanyang Technological University\qquad \textsuperscript{7}Beijing Jiaotong University}%
}

\begin{document}
\maketitle
\begin{abstract}
Reasoning segmentation requires models to infer targets from implicit user intent and generate pixel-level masks, but the scarcity of high-quality annotations limits model improvement and domain transfer. To address this challenge, we propose QuestSeg, a self-evolving framework that jointly improves task generation and target localization using only unlabeled images. The Questioner learns to generate direct descriptions and moderately challenging reasoning questions for the same target, guided by a mask-consensus reward that balances localization reliability and task difficulty. The Solver learns to segment the queried targets using representative description-side masks as pseudo-supervision. Through alternating optimization, the Questioner and Solver co-evolve, progressively improving task generation and segmentation performance. Furthermore, we observe that the task generation strategy learned through general self-evolution may still deviate from the task distribution of the target domain. We therefore introduce QuestSeg-TTE, a task-aware test-time evolution method that constructs an information bank from target-domain image-question pairs. Conditioning the Questioner on this bank enables domain-relevant task generation and better-aligned pseudo-supervision, thereby facilitating more effective Solver evolution without access to ground-truth masks. Extensive experiments across diverse benchmarks demonstrate that QuestSeg achieves highly competitive performance, including 73.0\% gIoU on the ReasonSeg test set without using ReasonSeg training data. QuestSeg-TTE further improves performance in specialized domains. 
\end{abstract}
\section{Introduction}
\label{sec:intro}

Reasoning segmentation requires models to infer user intent from implicit questions, integrate visual evidence with commonsense knowledge and contextual relationships, and generate pixel-level masks for the intended targets~\cite{lai2024lisa,ren2024pixellm}. Since the introduction of LISA~\cite{lai2024lisa}, vision-language models (VLMs) have become central to reasoning segmentation pipelines. These models connect language understanding with target localization, either by predicting bounding boxes to prompt a segmentation model or by encoding segmentation information in learned tokens~\cite{lai2024lisa,liu2025seg}. However, improving multimodal reasoning and adapting to specialized domains require substantial training data. This dependence presents several challenges: high-quality questions and the corresponding masks are costly to annotate, annotated datasets are difficult to reuse across domains, and existing training data may not always align with a model's evolving learning needs.

\begin{figure}[t]
  \centering
  \includegraphics[
    page=7,
    width=\columnwidth,
    trim=10bp 125bp 510bp 10bp,
    clip
  ]{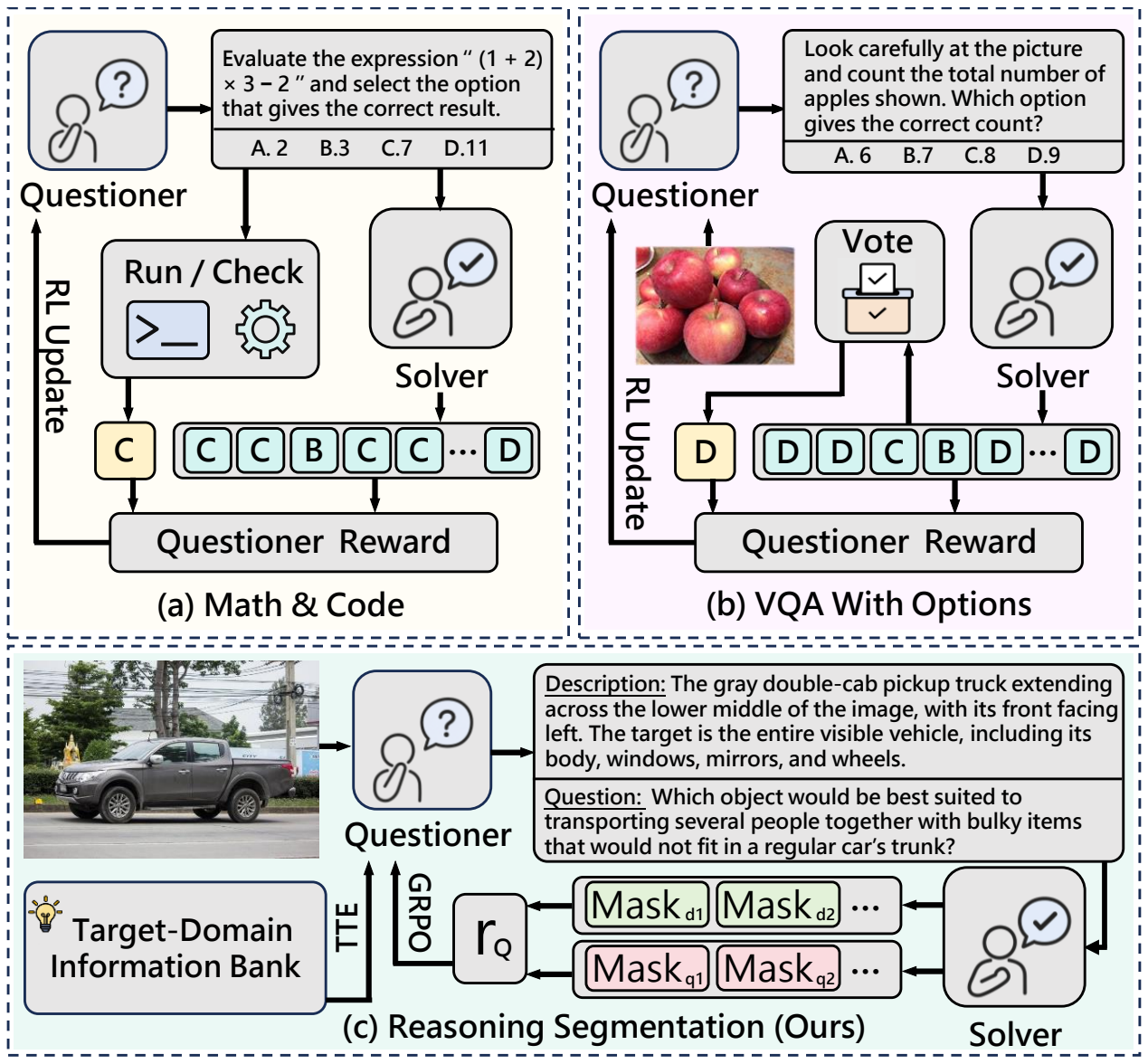}
  \caption{Representative questioner optimization schemes. (a) Execution-based feedback. (b) Answer-consensus feedback. (c) QuestSeg uses description-side consistency to constrain task generation and question-side consistency to regulate difficulty. QuestSeg-TTE further incorporates target-domain guidance.}
  \label{fig:motivation}
\end{figure}

Self-evolution offers a promising way to reduce reliance on fixed, pre-annotated training datasets. Methods such as Absolute Zero~\cite{NEURIPS2025_9837dc00}, V-Zero~\cite{wang2026v}, and Video-Zero~\cite{zhang2026video} organize self-evolution around complementary roles in task generation and task solving. Models autonomously generate training tasks and derive learning signals from interactions between these roles, enabling iterative improvement. This ability to construct both tasks and supervision makes self-evolution particularly appealing for reasoning segmentation, where high-quality question--mask annotations remain a major bottleneck.

Based on the above discussion, we propose QuestSeg, a novel self-evolving framework that jointly improves task generation and reasoning segmentation through a Questioner–Solver closed loop. Specifically, the Questioner generates questions for unlabeled images, while the Solver learns to perform reasoning segmentation based on these image-question pairs. Both are alternately optimized through a self-play mechanism. However, developing such a framework faces two key challenges: (1) existing self-evolution reward mechanisms overlook factors essential to reasoning segmentation, such as spatial localizability; and (2) the quality of generated questions and pseudo-labels can vary, potentially introducing low-quality training data that degrades model performance. To address these challenges, we first introduce a structured reward mechanism tailored to reasoning segmentation, which guides the optimization of both the Questioner and Solver by considering multiple factors such as target localizability, reasoning difficulty, and pseudo-label reliability. Furthermore, we introduce a sample selection strategy into the self-evolution process to ensure reliable supervision from generated questions and pseudo-labels, thereby mitigating the negative impact of low-quality generated data. Together, these designs enable QuestSeg to effectively improve reasoning segmentation performance without requiring human-annotated questions or segmentation masks.


We observe that models evolved through QuestSeg still exhibit suboptimal performance in specialized application domains such as remote sensing. This is because QuestSeg performs general-purpose self-evolution without explicitly accounting for domain-specific requirements, and thus the questions generated by the Questioner may not adequately reflect the target-domain-specific requirements. To address this issue, built upon the basic QuestSeg, we further propose a task-aware test-time evolution method to improve reasoning segmentation performance when tested in specialized domains. Specifically, we introduce a target-domain information adapter that extracts domain-specific characteristics and integrates them into the Questioner, guiding it to generate questions better aligned with the target domain. An adaptive self-evolution strategy is further employed, forming a novel framework named QuestSeg-TTE that can progressively adapt the model to the target task distribution.


Our main contributions are summarized as follows:

\begin{itemize}
\item We propose QuestSeg, a self-evolving framework for reasoning segmentation. Through a Questioner–Solver framework with the task-tailored rewards and sample selection mechanism, the model undergoes self-evolution without requiring human-annotated questions or ground-truth segmentation masks.
\item We further extend the basic QuestSeg framework with a task-aware test-time evolution method, enabling the generally evolved model to effectively adapt to target domains through self-evolution during testing.
\item Extensive experiments demonstrate the high effectiveness of our method, showing strong performance on widely used reasoning segmentation benchmarks such as ReasonSeg, and substantial improvements on specialized-domain datasets such as robotics and remote sensing.
\end{itemize}

\section{Related Work}
\label{sec:related}
\paragraph{Reasoning Segmentation}
Image segmentation is a fundamental task in computer vision, enabling fine-grained understanding of visual scenes. Language-guided segmentation further connects this task with natural language understanding, with referring expression benchmarks evaluating target localization from textual descriptions~\cite{yu2016modeling,mao2016generation}. Recent advances in large vision-language models have extended this setting to reasoning segmentation. LISA introduces ReasonSeg to address implicit requests that require reasoning beyond explicit object descriptions~\cite{lai2024lisa}. Following this direction, PixelLM develops a pixel decoder and segmentation codebook for multi-target reasoning~\cite{ren2024pixellm}, while GLaMM integrates visually grounded language generation with segmentation masks~\cite{rasheed2024glamm}. Meanwhile, promptable segmentation models such as SAM and SAM 2 provide an interface for converting visual prompts into masks~\cite{kirillov2023segment,ravi2025sam}. Building on this capability, Seg-Zero connects reasoning and segmentation models through predicted location prompts and reinforcement learning~\cite{liu2025seg}. Reasoning segmentation has also been explored in specialized domains, including robotic affordance grounding~\cite{wang2026affordance} and geospatial pixel reasoning~\cite{li2025segearth}. Our work extends self-evolution to reasoning segmentation, using description-side and question-side mask consensus to guide task generation and Solver optimization.

\paragraph{Self-Evolution}
Self-evolution improves models through training data generated from their own outputs. Self-Instruct generates and filters instruction-following examples~\cite{wang2023self}, while STaR bootstraps reasoning with generated traces that yield correct answers~\cite{zelikman2022star}. More recent methods jointly optimize task generation and solving. Absolute Zero uses code execution to validate self-proposed tasks and solutions~\cite{NEURIPS2025_9837dc00}, R-Zero co-evolves a challenger and a solver~\cite{huang2026r}, and V-Zero extends questioner--solver co-evolution to unlabeled images~\cite{wang2026v}. Beyond execution-based verification, self-consistency aggregates answers across sampled reasoning paths~\cite{wang2022self}, providing a basis for consensus-based feedback. In visual settings, RemoteZero obtains feedback by verifying semantic consistency between predicted regions and queries~\cite{yao2026remotezero}. Building on these ideas, QuestSeg uses mask consensus to jointly assess task difficulty and localization reliability, guiding task generation and pseudo-supervision for reasoning segmentation.

\paragraph{Test-Time Adaptation}
Adapting models to unfamiliar domains at inference time has attracted growing interest. Test-time training uses self-supervised objectives~\cite{sun2020test}, Tent minimizes prediction entropy~\cite{wang2020tent}, and test-time prompt tuning adapts vision-language prompts through augmentation-based consistency and entropy minimization~\cite{shu2022test}. More recently, TTRL derives reinforcement learning signals from prediction consensus~\cite{NEURIPS2025_be690ea1}, while TTCS co-evolves a question synthesizer and a solver to construct test-time curricula~\cite{yang2026ttcs}. At the architectural level, adaptation is supported by LoRA-based weight updates~\cite{hu2021lora}, continuous prefix vectors~\cite{li2021prefix}, and zero-initialized attention gating in LLaMA-Adapter~\cite{zhang2023llama}. Our adapter builds on these architectural ideas. Unlike TTRL's direct adaptation on test questions and TTCS's synthesis of question variants, QuestSeg-TTE aggregates target-domain image--question pairs into compact task prototypes to guide the generation of new segmentation tasks.

\section{Preliminaries}
\label{sec:preliminaries}
Reasoning segmentation requires a model to predict a pixel-level binary mask $M$ for the target region given an image $I$ and a natural language query $q$, which typically describes the target indirectly through its function, commonsense knowledge, or relationships with other entities~\cite{lai2024lisa}. In our method, following Seg-Zero \cite{liu2025seg}, we adopt a simple yet effective architecture as the backbone: a VLM first predicts bounding boxes and positive points for the target objects, which are then used as geometric prompts by SAM 2~\cite{ravi2025sam} to generate pixel-level masks.

\begin{figure*}[tp]
    \centering
    \includegraphics[page=3,width=\textwidth,trim=4bp 105bp 23bp 3bp,clip]{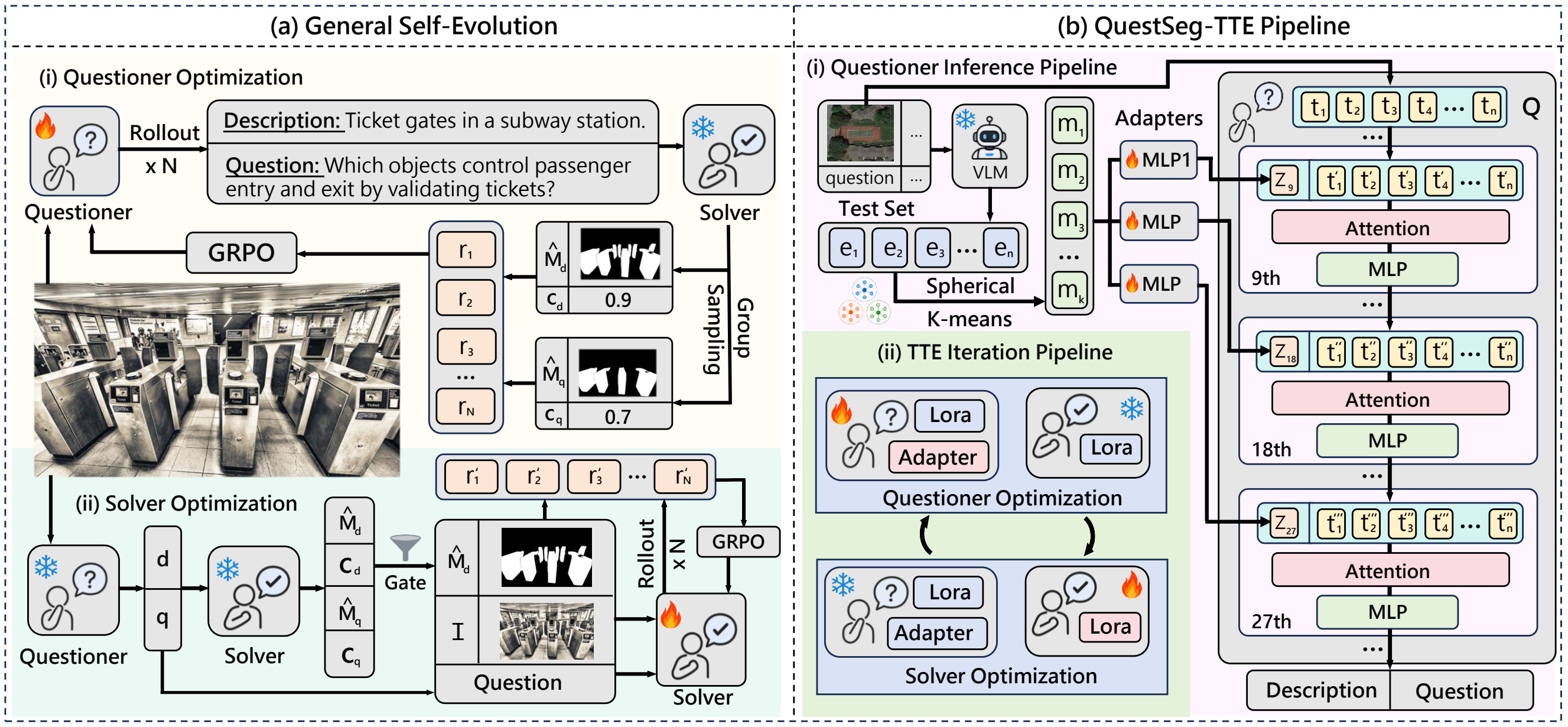}
    \caption{Overview of QuestSeg. (a) General Self-Evolution. The Questioner generates direct descriptions and indirect reasoning questions for the same target. Dual-path mask consensus guides Questioner optimization and provides pseudo-supervision for Solver training. (b) QuestSeg-TTE. Target-domain image--question pairs are encoded and clustered into a target-domain information bank, injected into the Questioner via adapters. The Questioner conditioned on this information bank generates domain-aligned training tasks for Solver adaptation.}
    \label{fig:method-overview}
\end{figure*}
\section{Method}
\label{sec:method}
This paper proposes a self-evolving framework for reasoning segmentation based on self-play mechanisms, designed to reduce the reliance on large-scale manually annotated question-mask data of most existing methods. The framework comprises two components for pretraining and test-time adaptation respectively: (1) a general self-evolution method QuestSeg that enables autonomous pretraining for reasoning segmentation using large-scale unlabeled images, and (2) a task-aware test-time evolution method QuestSeg-TTE that further adapts the pretrained segmentation model to specific test domains in a self-evolved manner. These two components are detailed in Sec.~\ref{sec:general_self-evolution} and Sec.~\ref{sec:Task-Aware_TTE}, respectively.

\subsection{General Self-Evolution} 
\label{sec:general_self-evolution}

\paragraph{Basic Structure}
The general self-evolution method QuestSeg aims to improve the model's reasoning segmentation capabilities by leveraging large-scale unlabeled images from diverse domains. It operates by allowing the model to autonomously generate question-answer pairs from images and use them as supervision for self-improvement. The key challenge lies in ensuring that the generated questions can provide meaningful supervision for effective training. To address this challenge, we adopt a Questioner-Solver architecture and a difficulty-aware reward inspired by prior work~\cite{huang2026r,wang2026v}. The Questioner $\mathbf{Q}$ and Solver $\mathbf{S}$ share the same architecture described in Sec.~\ref{sec:preliminaries} and are initialized from the same pretrained weights, but are trained with separate LoRA adapters~\cite{hu2021lora}. As illustrated in Fig.~\ref{fig:method-overview}, given an unlabeled image $I$, $\mathbf{Q}$ is prompted to identify a segmentable target, generate its direct description $d$, and formulate a corresponding implicit reasoning question $q$. $I$, $d$ and $q$ are then fed into the Solver $\mathbf{S}$ to predict the target mask $M$. After filtering, high-quality masks and their corresponding images, descriptions and questions are used to optimize both $\mathbf{Q}$ and $\mathbf{S}$. The following two paragraphs detail our proposed novel optimization strategies for the Questioner and Solver, respectively.

\paragraph{Questioner Optimization}
The Questioner $\mathbf{Q}$ is optimized to generate questions that provide more effective supervision for model training. To this end, we employ reinforcement learning with a novel reward function that jointly considers multiple key factors. For each input image, $\mathbf{Q}$ samples a group of
description--question pairs. For each pair $(d,q)$, we independently sample $N$ segmentation masks from Solver $\mathbf{S}$ conditioned on $d$ and $q$, yielding two mask sets $\{M_d^i\}_{i=1}^N$ and $\{M_q^i\}_{i=1}^N$, respectively. We consider two masks $M^1$ and $M^2$ equivalent ($M^1 = M^2$) if their IoU exceeds 0.5. Based on this criterion, we identify the largest subset $\mathcal{C}_d \subseteq \{M_d^j\}_{j=1}^{N}$ in which every pair of masks is equivalent. Let $\mathcal{J}_d \subseteq \{1,\ldots,N\}$ denote the indices of the masks in $\mathcal{C}_d$. We then select the mask $\hat{M}_d$ with the highest total IoU within this group as the consensus mask, defined as:
\begin{equation}
    \hat M_d=M_d^{i^*},\quad
    i^*=\argmax_{i\in \mathcal{J}_d}
    \sum_{k\in \mathcal{J}_d}
    \operatorname{IoU}(M_d^i,M_d^k).
    \label{eq:consensus}
\end{equation}
We apply the same procedure to obtain $\mathcal{C}_q$, its index set $\mathcal{J}_q$, and the consensus mask $\hat{M}_q$ for the question-side mask set $\{M_q^i\}_{i=1}^N$. The reward $r_Q$ for optimizing $\mathbf{Q}$ is then defined as:
\begin{equation}
    \begin{aligned}
        &c_d = |\mathcal{C}_d| / N,\quad c_q = |\mathcal{C}_q| / N,\\[4pt]
        &s = \mathds{1}\bigl(
        c_d \ge 1-c_d \;\land\;
        c_d \ge c_q \;
        \bigr), \\[4pt]
        &r_Q = -1 \quad \text{if } s = 0, \quad
        \text{otherwise } \min(c_q, 1-c_q),
    \end{aligned}
    \label{eq_rq}
\end{equation}
where $|\mathcal{C}_d|$ denotes the number of masks in $\mathcal{C}_d$. $c_d = |\mathcal{C}_d|/N$ measures the consistency of the model's predictions, serving as a confidence estimate that can reflect prediction reliability \cite{li2023confidence, feofanov2019transductive}. $s$ ensures that a question $q$ is considered valid only if it satisfies: (1) \emph{localizability}, requiring the confidence of the mask predicted from the direct description to exceed its uncertainty ($c_d \ge 1-c_d$), thereby ensuring sufficient quality of the pseudo-mask label; and (2) \emph{difficulty ordering}, requiring the direct description $d$ to yield a more confident prediction than the more abstract and indirect question $q$ ($c_d \ge c_q$), thereby facilitating subsequent Solver training as described in the next paragraph. For valid questions, the reward $\min(c_q, 1-c_q)$ encourages $\mathbf{Q}$ to generate moderately challenging questions by penalizing both trivially easy and excessively difficult ones, which provide limited value for model training.

\paragraph{Solver Optimization}
Given an unlabeled image $I$, the Solver $\mathbf{S}$ is optimized using the descriptions $d$ and reasoning questions $q$ generated by the Questioner $\mathbf{Q}$. We first apply a filtering mechanism based on the same criteria defined by $s$ in Eq.~\eqref{eq_rq} to select suitable training samples that provide high-quality supervision for the Solver. For each selected sample, the Solver generates a set of masks based on the question $q$, and the reward $r_S$ for each predicted mask $M$ is computed as follows:
\begin{equation}
    r_S=\begin{cases}
    1, & \text{if } M=\hat M_d,\\
    0, & \text{if } M\ne\hat M_d,\\
    -1, & \text{invalid output protocol},
    \end{cases}
    \label{eq:sreward}
\end{equation}
where $\hat{M}_d$ is the description-side consensus mask defined in Eq.~\eqref{eq:consensus}, serving as the pseudo-label for reward computation. Specifically, a reward of 1 is assigned if the predicted mask $M$ is sufficiently similar to $\hat M_d$.

\paragraph{Questioner-Solver Co-Evolution}
With the rewards $r_Q$ and $r_S$ defined for the Questioner $\mathbf{Q}$ and Solver $\mathbf{S}$, respectively, we introduce an iterative optimization strategy to enable their collaborative co-evolution. Specifically, each iteration consists of three steps: (1) \textit{Questioner Optimization}: We freeze $\mathbf{S}$ and optimize $\mathbf{Q}$ using GRPO~\cite{shao2024deepseekmath} with the reward $r_Q$ via LoRA. (2) \textit{Data Preparation}: The updated $\mathbf{Q}$ generates descriptions and reasoning questions for unlabeled images. (3) \textit{Solver Optimization}: We freeze $\mathbf{Q}$ and optimize $\mathbf{S}$ using GRPO with the reward $r_S$ via LoRA. These steps are repeated, with the updated $\mathbf{Q}$ and $\mathbf{S}$ serving as the initialization for the next iteration. Through this process, $\mathbf{Q}$ and $\mathbf{S}$ provide mutual feedback and progressively improve each other, achieving collaborative self-evolution.

\subsection{Task-Aware Test-Time Evolution}
\label{sec:Task-Aware_TTE}
Although the general self-evolution method QuestSeg improves reasoning segmentation using large-scale unlabeled data, our experiments show that its performance remains unsatisfactory in downstream domains such as remote sensing, primarily because the questions generated by the Questioner $\mathbf{Q}$ lack domain specificity. To address this limitation, we further propose QuestSeg-TTE, which introduces a task-aware test-time self-evolution mechanism used in the inference stage. By capturing the target-domain question distribution from the test set and using it to condition the Questioner, QuestSeg-TTE enables domain-specific self-evolution to improve the model's adaptability to downstream tasks.

\paragraph{Target-Domain Information Adapter}
To enable test-time adaptive self-evolution, a straightforward approach is to prepend question examples from all available test samples to the Questioner $\mathbf{Q}$'s input context to guide domain-specific question generation. However, this approach incurs prohibitive computational costs. To address this issue, we introduce an information bank that efficiently captures the target-domain question distribution. Specifically, let $\mathcal{T} = \{(I_i, q_i)\}_{i=1}^{N_T}$ denote the accessible image–question pairs in the test set. Each pair is processed by the VLM, and the hidden state of the last input token from the VLM's final block is L2-normalized to obtain its sample embedding $e_i$, yielding $\{e_i\}_{i=1}^{N_T}$. 
To obtain a more compact representation for improving efficiency, we apply spherical $K$-means clustering~\cite{dhillon2001concept} to these embeddings, yielding clusters $\{\mathcal{K}_k\}_{k=1}^{K}$. We then store the mean embedding of each cluster as a generalized task token, collectively forming the target-domain information bank $\mathbf{M}_T$. This process is formulated as: 
\begin{equation}
    \begin{aligned}
        m_k &= \frac{1}{|\mathcal K_k|}\sum_{e_i\in\mathcal K_k}e_i, \\[4pt]
        \mathbf M_T &= [m_1;\ldots;m_K]\in\mathbb R^{K\times D},
    \end{aligned}
    \label{eq:task_bank}
\end{equation}
where $D$ denotes the dimensionality of the extracted embeddings. The resulting bank $\mathbf{M}_T$ compactly captures latent co-occurrence patterns between target-domain images and questions, providing contextual guidance for the Questioner $\mathbf{Q}$ to generate domain-relevant questions. To further improve the effectiveness of this guidance, as shown in Figure~\ref{fig:method-overview}, we introduce an adapter-based information injection mechanism, with the adapter feature formulated as:
\begin{equation}
    Z_\ell=\GELU\bigl(\LN(\mathbf M_T)W_{\ell,1}+b_{\ell,1}\bigr)W_{\ell,2}+b_{\ell,2}.
    \label{eq:mlp}
\end{equation}
The resulting $Z_\ell$ is prepended to the original keys and values before self-attention in the VLM layers of $\mathbf{Q}$, with a zero-initialized scalar gate controlling its contribution to the attention output~\cite{li2021prefix,zhang2023llama}. This enables $\mathbf{Q}$ to leverage image-question association patterns from the test set as contextual guidance, effectively improving the alignment of generated questions with the target-domain distribution.

\begin{figure}[t]
  \centering
  \includegraphics[
    page=4,
    width=\columnwidth,
    trim=2bp 330bp 512bp 2bp,
    clip
  ]{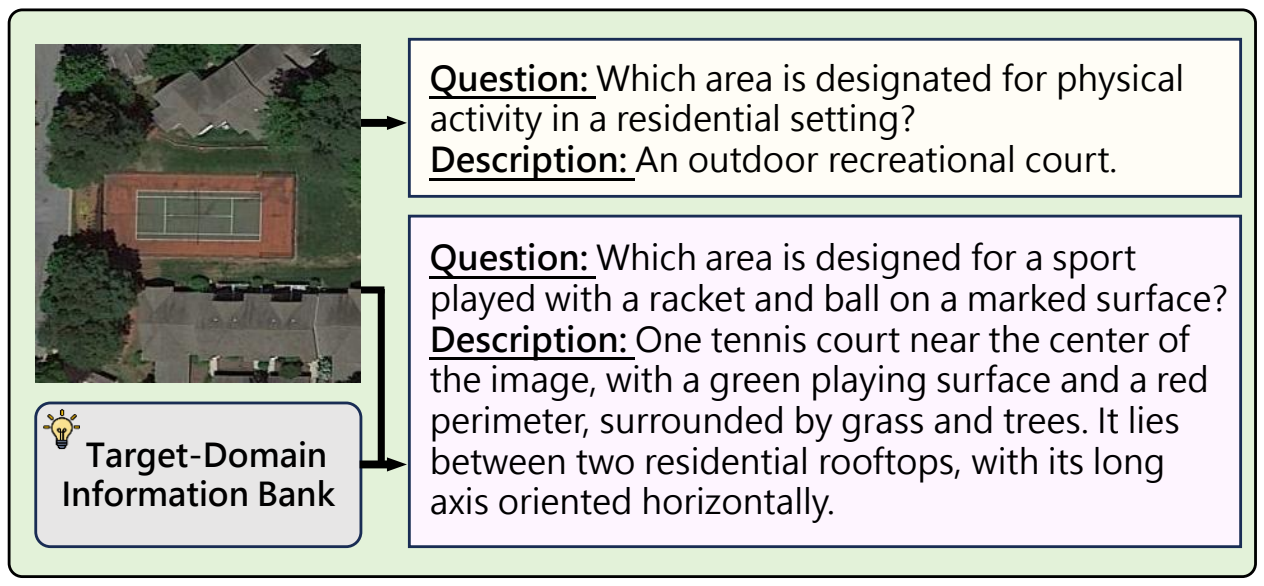}

  \caption{Effect of the information bank on target-domain questioning. Without the information bank, the Questioner generates a generic question and a coarse target description. Incorporating the target-domain information bank enables more discriminative question generation and a more precise, spatially grounded description of the target object.}
  \label{fig:method-domain-shift}
\end{figure}

\paragraph{Training Mechanism for Test-Time Evolution}
With the adapter mechanism introduced above, test-time self-evolution follows a procedure similar to general self-evolution, using test-set images to generate questions and optimize the Questioner and Solver as described in Sec.~\ref{sec:general_self-evolution}. The key difference lies in Questioner optimization: the LoRA parameters learned during general self-evolution are frozen to preserve the acquired general knowledge, while only the newly introduced adapter modules are updated for target-domain adaptation. The Solver is optimized using the same procedure as in general self-evolution. Through this self-play-driven evolution process, the model progressively adapts to the target domain, improving its performance on domain-specific downstream tasks.

\section{Experiments}
\label{sec:exp}
\subsection{Implementation Details}
\paragraph{Models and Training Settings}
We implement our method on Qwen3-VL-4B-Instruct and Qwen3-VL-8B-Instruct~\cite{bai2025qwen3}, with a frozen SAM 2~\cite{ravi2025sam} serving as the segmentation module. For general self-evolution, SA-1B~\cite{kirillov2023segment} serves as the only source of unlabeled images. Following the procedure described in Sec.\ref{sec:general_self-evolution}, we perform five iterations in total. For TTE, we initialize from the general self-evolution LoRA and perform adaptation exclusively on image--question pairs from the corresponding target-domain test set, under a test-time domain adaptation setting~\cite{liang2025comprehensive}. All experiments are conducted on 8 NVIDIA A800 GPUs. Full training procedures and implementation details are provided in \textbf{Supp}.

\paragraph{Evaluation Benchmarks}
For general self-evolution, we primarily report results on ReasonSeg~\cite{lai2024lisa}, and further evaluate generalization and robustness on RefCOCO, RefCOCO+~\cite{kazemzadeh2014referitgame,yu2016modeling}, and RefCOCOg~\cite{mao2016generation}. For TTE, we evaluate our method on ReasonAff~\cite{wang2026affordance}, a reasoning segmentation dataset in the robotics domain, and EarthReason~\cite{li2025segearth}, a remote sensing dataset. Following standard practice, we report gIoU and cIoU as our primary evaluation metrics. Specifically, gIoU measures segmentation performance by averaging the IoU across individual samples, assigning equal importance to targets regardless of their size. In contrast, cIoU aggregates intersection and union areas over the entire dataset, providing an overall assessment of pixel-level segmentation quality. All reported results from our experiments are averaged over random seeds.

\subsection{Main Results}
\paragraph{Comparison on ReasonSeg}
As shown in Table~\ref{tab:exp-reasonseg}, we compare our method against recent reasoning segmentation approaches on ReasonSeg. Compared with the frozen backbones, QuestSeg-4B and QuestSeg-8B achieve substantial improvements of 8.5 and 7.2 percentage points in test gIoU, respectively, alongside gains of 10.2 and 10.5 points in cIoU. Remarkably, with only a 4B backbone, our method achieves state-of-the-art-level performance on the ReasonSeg test set, reaching 72.1\% gIoU and outperforming numerous methods built upon substantially larger models. Furthermore, scaling from 4B to 8B brings additional performance gains, demonstrating the promising scalability of our approach.

\begin{table}[t]
  \caption{Reasoning segmentation results on ReasonSeg (\%). \textbf{RS} indicates training on ReasonSeg training set. \QuestBlank{} denotes unreported results. Bold and underline indicate the overall best and the best without training on the ReasonSeg training set, respectively.}
  \label{tab:exp-reasonseg}

  \centering
  \small
  \setlength{\tabcolsep}{1pt}
  \renewcommand{\arraystretch}{1.10}

  \begin{tabular*}{\columnwidth}{@{}l@{\extracolsep{\fill}}cc*{4}{c}@{}}
    \toprule
    \multirow{2}{*}{\textbf{Method}}
      & \multirow{2}{*}{\textbf{Pub}}
      & \multirow{2}{*}{\textbf{RS}}
      & \multicolumn{2}{c}{\textbf{Val}}
      & \multicolumn{2}{c}{\textbf{Test}} \\
    \cmidrule(lr){4-5}\cmidrule(lr){6-7}
      & & & \textbf{gIoU} & \textbf{cIoU}
        & \textbf{gIoU} & \textbf{cIoU} \\
    \midrule
    LISA-7B~\cite{lai2024lisa}
      & CVPR'24 & $\checkmark$ & 61.3 & 62.9 & 55.6 & 56.9 \\
    READ-7B~\cite{qian2025reasoning}
      & CVPR'25 & $\checkmark$ & 59.8 & 67.6 & 58.5 & 58.6 \\
    SELF1E-8B~\cite{zhang2026rethinking}
      & CVPR'26 & $\checkmark$ & 65.9 & 69.7 & 65.7 & 67.0 \\
    AnchorSeg-13B~\cite{qian2026anchorseg}
      & ACL'26 & $\checkmark$ & 67.9 & \textbf{73.0} & 67.7 & 68.1 \\
    DPAD-7B~\cite{yang2026discriminative}
      & CVPR'26 & $\times$ & 63.1 & 61.2 & 60.8 & 57.5 \\
    ConverSeg-Net-7B~\cite{sahoo2026conversational}
      & CVPR'26 & $\times$ & 59.8 & 55.5 & 58.7 & 61.8 \\
    VisionReasoner-7B~\cite{liu2026visionreasoner}
      & ICLR'26 & $\times$ & 66.3 & \QuestBlank & 63.6 & \QuestBlank \\
    DGSeg-7B~\cite{zeng2026dgseg}
      & ECCV'26 & $\times$ & 69.6 & 65.5 & 67.3 & 63.6 \\
    RSAgent-7B~\cite{he2025rsagent}
      & ICML'26 & $\times$ & 69.0 & 68.3 & 66.5 & 57.9 \\
    SegCompass-13B~\cite{lu2026segcompass}
      & CVPR'26 & $\times$ & 67.4 & 67.2 & 64.2 & 66.5 \\
    SAM3 Agent-72B\cite{carion2026sam}
      & ICLR'26 & $\times$ & 74.6 & 65.1 & 70.8 & 64.0 \\
    StAR-32B~\cite{yun2026star}
      & ECCV'26 & $\times$ & \QuestBlank & \QuestBlank & 72.1 & 67.3 \\
    \midrule
    Frozen backbone-4B
      & -- & $\times$ & 65.9 & 61.3 & 63.6 & 56.1 \\
    Frozen backbone-8B
      & -- & $\times$ & 67.5 & 62.9 & 65.8 & 58.5 \\
    \midrule
    \textbf{QuestSeg-4B}
      & -- & $\times$ & 74.1 & 68.9 & 72.1 & 66.3 \\
    \textbf{QuestSeg-8B}
      & -- & $\times$ & \underline{\textbf{75.6}} & \underline{70.6}
      & \underline{\textbf{73.0}} & \underline{\textbf{69.0}} \\
    \bottomrule
  \end{tabular*}
  
\end{table}

\paragraph{Comparison on Referring Expression Segmentation}
We further evaluate the transferability of our method on RefCOCO, RefCOCO+, and RefCOCOg. As shown in Table~\ref{tab:exp-refcoco}, QuestSeg-4B achieves 83.1\%, 81.5\%, and 77.3\% gIoU on RefCOCO testA, RefCOCO+ testA, and RefCOCOg test, respectively. Trained exclusively through self-evolution on unlabeled SA-1B images, QuestSeg-4B achieves performance competitive with larger models trained on RES datasets.

\begin{table}[t]
  \caption{Comparison of methods on RefCOCO, RefCOCO+, and RefCOCOg benchmarks. RefCOCOg uses the UMD split~\cite{nagaraja2016modeling}. Bold indicates the overall best.}
  \label{tab:exp-refcoco}

  \centering
  \small
  \setlength{\tabcolsep}{1pt}
  \renewcommand{\arraystretch}{1.10}

  \begin{tabular*}{\columnwidth}{@{}l@{\extracolsep{\fill}}cccc@{}}
    \toprule
    \multirow{2}{*}{\textbf{Method}}
      & \multirow{2}{*}{\textbf{Pub}}
      & \textbf{RCO}
      & \textbf{RCO+}
      & \textbf{RCOg} \\
      & & \textbf{testA} & \textbf{testA} & \textbf{test} \\
    \midrule
    \multicolumn{5}{@{}l}{\textit{Metric: cIoU}} \\
    \midrule
    LISA-7B~\cite{lai2024lisa}
      & CVPR'24 & 79.1 & 70.8 & 70.6 \\
    GSVA-7B~\cite{xia2024gsva}
      & CVPR'24 & 78.9 & 69.6 & 73.3 \\
    READ-7B~\cite{qian2025reasoning}
      & CVPR'25 & 80.2 & 73.7 & 71.4 \\
    POPEN-7B~\cite{zhu2025popen}
      & CVPR'25 & 82.0 & 77.0 & 75.6 \\
    Text4Seg-7B~\cite{lan2025text4seg}
      & ICLR'25 & 81.7 & 77.9 & 75.3 \\
    SegAgent-7B~\cite{zhu2025segagent}
      & CVPR'25 & 81.4 & 75.8 & 75.2 \\
    SAM3 Agent~\cite{carion2026sam}
      & ICLR'26 & 77.6 & 71.1 & 74.0 \\
    SAM-Veteran-32B~\cite{du2026sam}
      & ICLR'26 & 80.4 & 77.4 & 73.4 \\
    DGSeg-7B~\cite{zeng2026dgseg}
      & ECCV'26 & 80.3 & 76.4 & 73.9 \\
    RISE-7B~\cite{zhou2026reasoning}
      & AAAI'26 & 79.7 & 77.7 & 73.4 \\
    DPAD~\cite{yang2026discriminative}
      & CVPR'26 & 79.3 & 74.7 & 72.6 \\

    \textbf{QuestSeg-4B}
      & -- & \textbf{82.5} & \textbf{80.2} & \textbf{75.7} \\
    \midrule
    \multicolumn{5}{@{}l}{\textit{Metric: gIoU}} \\
    \midrule
    Prompt-RIS~\cite{shang2024prompt}
      & CVPR'24 & 81.2 & 76.6 & 71.3 \\
    EEVG~\cite{chen2024efficient}
      & ECCV'24 & 80.9 & 76.7 & 73.5 \\
    VisionReasoner-7B~\cite{liu2026visionreasoner}
      & ICLR'26 & 78.9 & 74.9 & 71.3 \\
    Dr.~Seg~\cite{sun2026dr}
      & CVPR'26 & 80.2 & 76.8 & 74.2 \\
    ConverSeg-Net-7B~\cite{sahoo2026conversational}
      & CVPR'26 & 81.8 & 79.7 & 76.0 \\
    \textbf{QuestSeg-4B}
      & -- & \textbf{83.1} & \textbf{81.5} & \textbf{77.3} \\
    \bottomrule
  \end{tabular*}
  
\end{table}

\paragraph{Comparison on Test-Time Adaptation}
We compare QuestSeg-TTE with several recent TTA methods on ReasonAff and EarthReason, including     TTRL~\cite{NEURIPS2025_be690ea1}, TTRV~\cite{singh2026ttrv}, CANL~\cite{liu2026learning}, SCOPE~\cite{wang2026beyond}, TLM~\cite{hu2025test} and TTCS~\cite{yang2026ttcs}. All methods follow the same training budget; more implementation details are provided in \textbf{Supp}. As shown in Table~\ref{tab:exp-tta}, existing reasoning segmentation methods exhibit limited generalization when applied directly to unseen target domains. With TTE, our method further improves upon the general self-evolution checkpoint by 5.3/3.5 points in gIoU/cIoU on ReasonAff and 3.2/2.5 points on EarthReason, achieving the best performance on all metrics. These results suggest that our Questioner effectively captures target-domain knowledge, enabling the Solver to produce more accurate segmentation predictions in the target domains.


\begin{table}[t]
  \caption{TTA results on specialized-domain test sets (\%). ReasonAff and EarthReason use $K=4$ and $K=5$ prototypes in their information banks, respectively, and QuestSeg-TTE performs 3 self-evolution iterations in both cases. General QuestSeg-4B is the reference model without adaptation.}
  \label{tab:exp-tta}

  \centering
  \small
  \setlength{\tabcolsep}{1pt}
  \renewcommand{\arraystretch}{1.10}

  \begin{tabular*}{\columnwidth}{@{\extracolsep{\fill}}l*{4}{c}@{}}
    \toprule
    \multicolumn{1}{c}{\multirow{2}{*}{\textbf{Method}}}
      & \multicolumn{2}{c}{\textbf{ReasonAff}}
      & \multicolumn{2}{c}{\textbf{EarthReason}} \\
    \cmidrule(lr){2-3}\cmidrule(lr){4-5}
      & \textbf{gIoU} & \textbf{cIoU}
      & \textbf{gIoU} & \textbf{cIoU} \\
    \midrule
    \multicolumn{5}{@{}l}{\textcolor{gray}{Methods w/o TTA}} \\
    LISA-13B~\cite{lai2024lisa} & 29.0 & 25.0 & 41.1 & 38.4 \\
    PixelLM-13B~\cite{ren2024pixellm} & 32.5 & 30.8 & 39.0 & 42.3 \\
    Seg-Zero-7B~\cite{liu2025seg} & 39.8 & 33.2 & 52.9 & 51.2 \\
    VisionReasoner-7B~\cite{liu2026visionreasoner} & 40.7 & 30.3 & 52.2 & 48.3 \\
    Qwen3-VL-4B-Instruct & 28.1 & 26.2 & 52.8 & 51.0 \\
    QuestSeg-4B & 45.0 & 41.6 & 59.5 & 56.1 \\

    \midrule
    \multicolumn{5}{@{}l}{\textcolor{gray}{Methods with TTA}} \\
    TTRL(NeurIPS'25)~\cite{NEURIPS2025_be690ea1} & 47.7 & 41.7 & 60.7 & 55.7 \\
    TTRV(CVPR'26)~\cite{singh2026ttrv} & 48.0 & 41.6 & 61.1 & 55.9 \\
    CANL(ECCV'26)~\cite{liu2026learning} & 48.9 & 42.3 & 60.6 & 56.9 \\
    SCOPE(ACL'26)~\cite{wang2026beyond} & 48.3 & 42.4 & 60.9 & 55.8 \\
    TLM(ICML'25)~\cite{hu2025test} & 48.9 & 43.7 & 61.9 & 58.5 \\
    TTCS(NeurIPS'26)~\cite{yang2026ttcs} & 48.9 & 42.9 & 60.9 & 56.3 \\
    \textbf{QuestSeg-TTE-4B} & \textbf{50.3} & \textbf{45.1} & \textbf{62.7} & \textbf{58.6} \\
    \bottomrule
  \end{tabular*}
\end{table}

%
%

\begin{figure}[t]
  \centering
  \includegraphics[
    page=6,
    width=\columnwidth,
    trim=15bp 210bp 300bp 10bp,
    clip
  ]{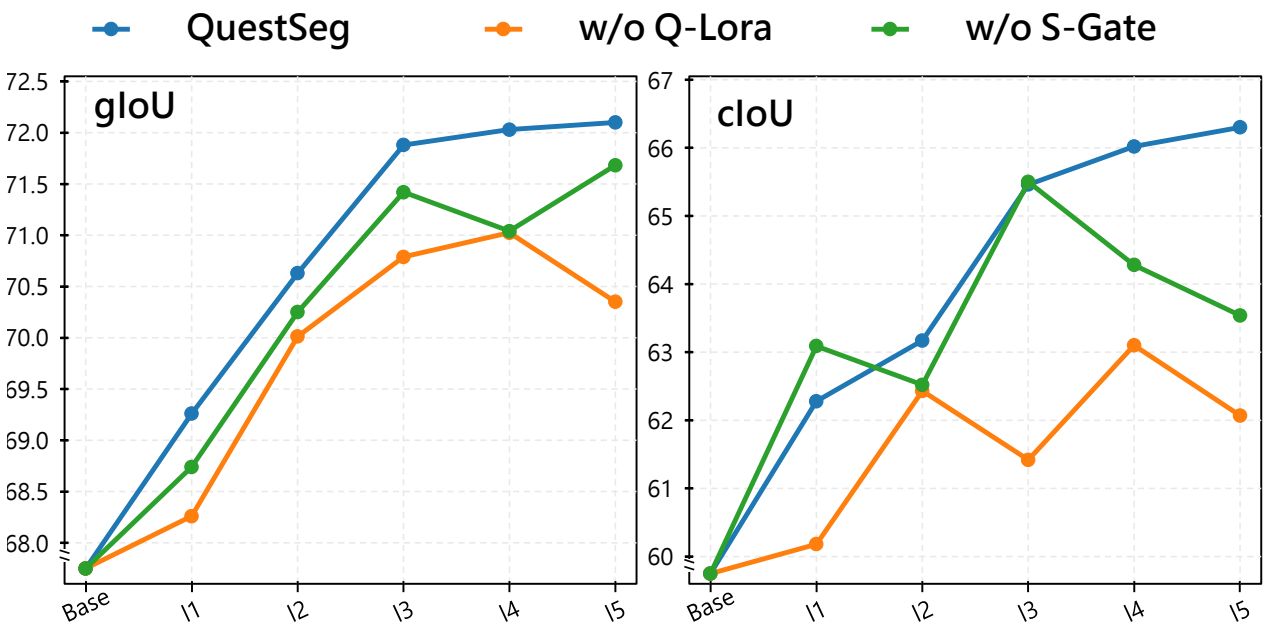}

  \caption{Ablation of general self-evolution on the ReasonSeg test set with a 4B backbone. We report gIoU (left) and cIoU (right), in percent, for the initial model (Base) and five self-evolution rounds (I1--I5). QuestSeg is compared with variants without Questioner LoRA updates (w/o Q-LoRA) and without the sample filtering gate in Solver data preparation (w/o S-Gate).}
  \label{fig:ReasonSeg-Ablation}
\end{figure}

\subsection{Ablation Study}
\label{sec:exp-ablation}
\paragraph{Ablation Study of General Self-Evolution}
We conduct ablation experiments on the ReasonSeg dataset over five self-evolution rounds using Qwen3-VL-4B-Instruct as the backbone.
As shown in Fig.~\ref{fig:ReasonSeg-Ablation}, the full model achieves the highest final gIoU and cIoU.
Disabling Questioner updates (\textit{w/o Q-LoRA}) or removing the sample filtering gate during Solver data preparation (\textit{w/o S-Gate}) reduces the final performance, with the former causing a larger degradation.
This result highlights the importance of continuously adapting task generation to the evolving Solver, while also supporting the role of sample filtering in maintaining the quality of pseudo-supervision.
Moreover, the full model improves steadily across successive rounds, whereas both ablated variants exhibit fluctuations, particularly in cIoU.
The gains become smaller toward the final rounds, suggesting that repeated Questioner--Solver interaction yields cumulative improvements that gradually approach a plateau under the current training setup.
Overall, adaptive questioning and sample filtering jointly contribute to effective and stable self-evolution. We further analyze the impact of mask-matching thresholds on self-evolution performance in \textbf{Supp}.

\paragraph{Ablation Study of Test-Time Evolution}
Table~\ref{tab:exp-tte-ablation} compares Questioner update strategies and information bank configurations on the ReasonAff test set under the same self-evolution budget. Even with a fixed Questioner, test-time evolution improves gIoU/cIoU from 44.98/41.55 to 48.72/42.72, showing that the Solver benefits from the generated training samples. Updating the Questioner's LoRA further improves performance to 49.15/44.32, demonstrating the value of adapting task generation to the target domain. With the information bank replaced by zeros, Questioner adapter updates yield 49.27/44.35. Incorporating target-domain prototypes into the same adapter architecture further improves performance to 50.26/45.06. The information bank provides target-domain context through these adapters, guiding the Questioner to generate better-aligned training tasks for the Solver. These results highlight the effectiveness of task-aware generation for target-domain adaptation.

\begin{figure*}[t]
    \centering
    \includegraphics[page=5,width=\textwidth,trim=6bp 400bp 77bp 3bp,clip]{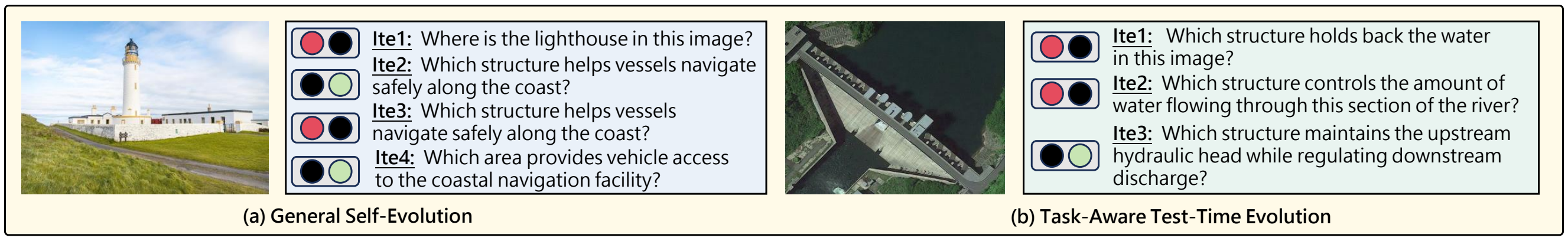}
    \caption{Qualitative examples generated during data preparation using the Questioner checkpoint obtained at the end of each self-evolution round. Left: Reward-guided self-evolution encourages the Questioner to move from explicit or repetitive formulations toward indirect reasoning questions and new visual targets. Right: Task-aware self-evolution progressively generates more specialized questions, evolving from broad functional descriptions to precise domain-specific reasoning. Red and green indicators denote samples failing and passing the mask-consensus selection criterion, respectively.}
    \label{fig:qualitative-comparison}
\end{figure*}

\begin{table}[t]
  \caption{Ablation of task-aware generation and update strategies on the ReasonAff test set (\%). QuestSeg w/o TTE denotes direct inference using QuestSeg-4B without test-time adaptation. The Zero Bank variant replaces target-domain prototypes with zeros while retaining adapter updates. Full TTE freezes the general Questioner LoRA and trains its information adapters during Questioner optimization. All TTE variants follow the same training budget.}
  \label{tab:exp-tte-ablation}

  \centering
  \small
  \setlength{\tabcolsep}{1pt}
  \renewcommand{\arraystretch}{1.10}

    \begin{tabular*}{\columnwidth}{@{\extracolsep{\fill}}l*{2}{c}@{}}
        \toprule
        \multicolumn{1}{c}{\textbf{Variant}} & \textbf{gIoU} & \textbf{cIoU} \\
        \midrule
        Frozen backbone-4B & 28.05 & 26.15 \\
        QuestSeg w/o TTE & 44.98 & 41.55 \\
        QuestSeg-TTE (Frozen Questioner) & 48.72 & 42.72 \\
        QuestSeg-TTE (Questioner LoRA) & 49.15 & 44.32 \\
        QuestSeg-TTE (Adapter with Zero Bank) & 49.27 & 44.35 \\
        \midrule
        \textbf{QuestSeg-TTE (Adapter with Target Bank)} & \textbf{50.26} & \textbf{45.06} \\
        \bottomrule
    \end{tabular*}

\end{table}

\begin{table}[t]
  \caption{Ablation of the number of information bank prototypes on the ReasonAff test set, reporting gIoU/cIoU (\%). We vary the number of prototypes $K$ to examine the representational granularity of the information bank; the main configuration uses $K=4$, and the best value for each metric is shown in bold.}
  \label{tab:exp-cluster-ablation}

  \centering
  \small
  \setlength{\tabcolsep}{1pt}
  \renewcommand{\arraystretch}{1.10}

  \begin{tabular*}{\columnwidth}{@{\extracolsep{\fill}}l*{5}{c}@{}}
    \toprule
    $\boldsymbol{K}$ & $2$ & $\mathbf{4}$ & $6$ & $8$ & $10$ \\
    \midrule
    \textbf{gIoU} & 49.94 & \textbf{50.26} & 49.50 & 48.52 & 49.04 \\
    \textbf{cIoU} & 44.39 & \textbf{45.06} & 43.35 & 42.27 & 43.81 \\
    \bottomrule
  \end{tabular*}
\end{table}

\begin{figure}[t]
  \centering
  \includegraphics[
    page=8,
    width=\columnwidth,
    trim=12bp 100bp 432bp 3bp,
    clip
  ]{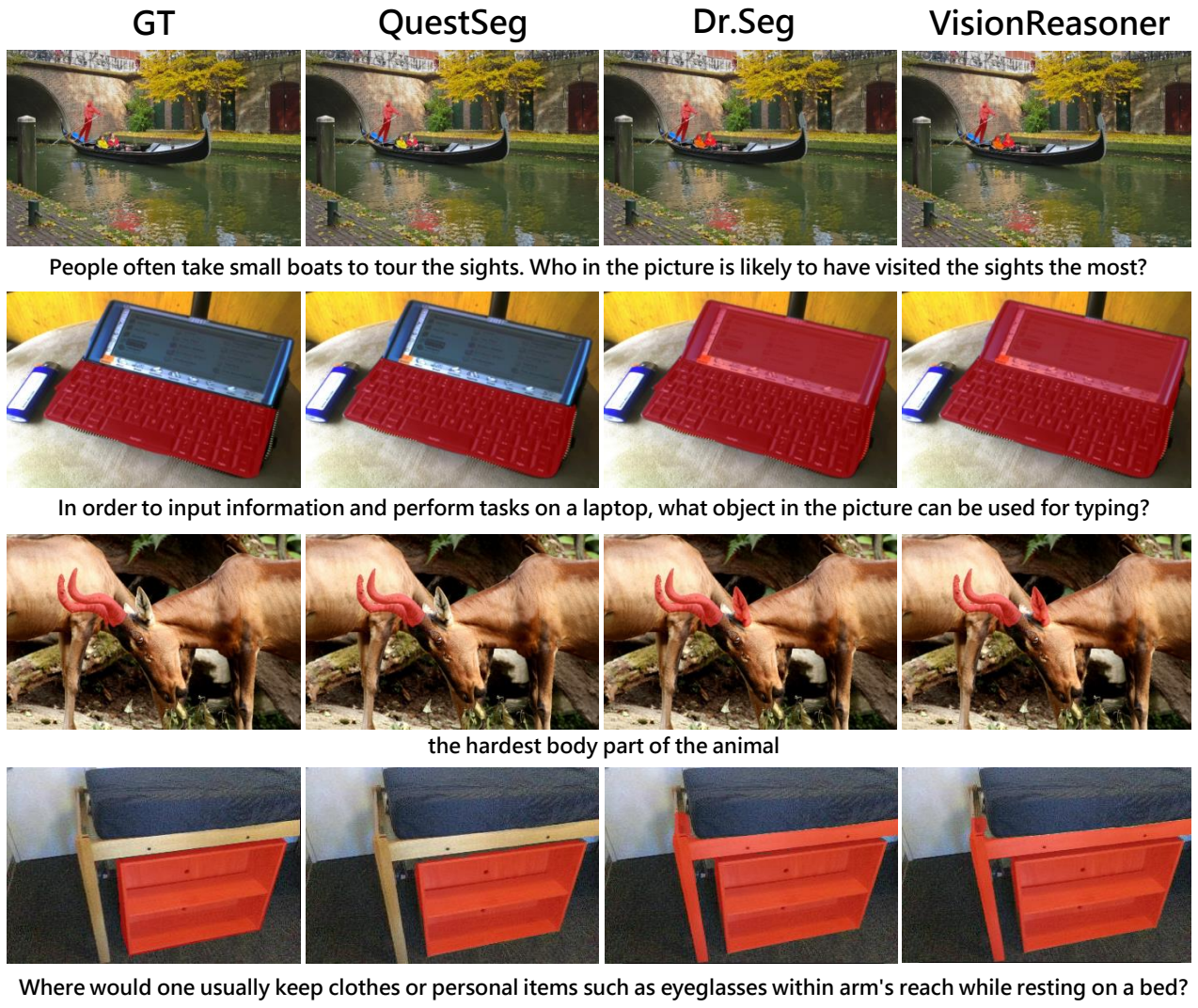}

  \caption{From left to right, we show the ground truth (GT) and predictions from QuestSeg, Dr.~Seg, and VisionReasoner. Red regions indicate segmentation masks. QuestSeg achieves more accurate target localization across diverse reasoning questions, with predictions closely aligned with the ground truth.}
  \label{fig:4_comparision}
\end{figure}
\paragraph{Ablation Study of Cluster Number}
Table~\ref{tab:exp-cluster-ablation} investigates the effect of the number of prototypes in the information bank ($K$) on ReasonAff. The best performance is achieved at $K=4$, reaching 50.26/45.06 gIoU/cIoU. These results indicate that the number of prototypes influences adaptation performance. We believe that too few prototypes fail to capture the diversity of target-domain tasks, while too many may fragment shared patterns and introduce noise. An appropriate number of prototypes therefore balances representational diversity and compactness, allowing the information bank to guide domain-specific question generation more effectively and achieve the best performance.

\subsection{Qualitative Comparison}

\paragraph{Question Evolution}
Figure~\ref{fig:qualitative-comparison} illustrates how the Questioner adapts to an evolving Solver. In general self-evolution, it initially asks directly for the lighthouse. Guided by the difficulty-aware reward, it then shifts to the lighthouse's navigational role, turning a simple localization task into a reasoning challenge. When a similar question reappears in the third iteration, the Solver has grown more consistent, making it less rewarding. The Questioner subsequently explores a new target: the road providing access to the lighthouse. This progression shows how the Questioner responds to the Solver's growing capabilities, continually adjusting task difficulty and expanding the diversity of generated questions. Task-aware self-evolution further guides the Questioner toward domain-specific reasoning. The questions progress from water retention to flow regulation, and finally to the relationship between upstream hydraulic head and downstream discharge. This progression illustrates how target-domain guidance encourages increasingly precise functional reasoning in question generation.      
 
\paragraph{Segmentation Results}
Figure~\ref{fig:4_comparision} compares the segmentation results of QuestSeg with those of Dr.~Seg~\cite{sun2026dr} and VisionReasoner~\cite{liu2026visionreasoner}. QuestSeg produces more accurate and complete masks across diverse reasoning tasks, demonstrating stronger target localization and fine-grained understanding. This is evident in the keyboard and bedside storage examples, where QuestSeg precisely isolates the intended regions while competing methods include surrounding structures. Additional qualitative comparisons are provided in \textbf{Supp}.
\section{Conclusion}
\label{sec:conclusion}
We present QuestSeg, a self-evolving framework for reasoning segmentation that learns from unlabeled images through collaborative Questioner–Solver optimization. By combining differentiated task difficulty with dual-path mask consensus, QuestSeg generates effective pseudo-supervision and progressively improves reasoning segmentation capabilities. Furthermore, we introduce QuestSeg-TTE, which incorporates target-domain information into question generation through adapters, enabling effective self-evolution in specialized domains. Experiments demonstrate that QuestSeg achieves competitive performance on ReasonSeg and RefCOCO benchmarks without task-specific annotations, while QuestSeg-TTE further improves gIoU by 5.3 and 3.2 percentage points on ReasonAff and EarthReason, respectively. These results highlight the potential of adaptive task generation and self-evolution for building scalable and transferable reasoning segmentation models.

\section*{LLM Usage Statement}

We used \textit{ChatGPT} to assist with manuscript editing and code refinement. For the manuscript, the tool was used to polish grammar, improve sentence structure, and refine paragraph organization across the main text. It also assisted in improving the clarity, conciseness, and fluency of technical descriptions. For code and implementation, the tool was used to review author-written code, explain technical details, and suggest improvements to code structure and readability.

%
%

{\small
  \bibliographystyle{ieeenat_fullname}
  \bibliography{main}
}

\appendix
\maketitlesupplementary

\section{Additional Experimental Details and Results}
\label{sec:supp-training}

\subsection{General Self-Evolution Details}
\label{sec:supp-general}
In each round, the Questioner
proposes description--question pairs $(d,q)$ for unlabeled SA-1B
images~\cite{kirillov2023segment}.
The updated Questioner generates pairs for Solver training. For each
retained pair, the Solver learns to predict the description-side
consensus mask $\hat M_d$ from $(I,q)$. Table~\ref{tab:supp-general-settings}
lists the sampling and training hyperparameters.

\suppressfloats[t] 
\begin{table}[t]
  \caption{Sampling and training settings for general self-evolution.}
  \label{tab:supp-general-settings}
  \centering
  \small
  \setlength{\tabcolsep}{1pt}
  \renewcommand{\arraystretch}{1.10}
  \begin{tabular*}{\columnwidth}{@{}l@{\extracolsep{\fill}}clc@{}}
    \toprule
    \multicolumn{2}{c}{\textbf{Sampling}} &
    \multicolumn{2}{c}{\textbf{Training}} \\
    \midrule
    Images per round       & 3,200     & Rounds                & 5 \\
    Pairs per image        & 5         & LoRA rank / $\alpha$  & 32 / 64 \\
    Responses              & 20        & Learning rate         & $10^{-6}$ \\
    Temperature            & 0.5       & KL coefficient $\beta$ & 0.001 \\
    \bottomrule
  \end{tabular*}
\end{table}

We train the Questioner and Solver with separate LoRA adapters using
GRPO~\cite{shao2024deepseekmath}. For each input, we standardize the
rewards of the sampled responses within the group. The clipped policy
loss then favors responses that score above the group average. We add
a KL penalty to keep the updated policy close to the frozen backbone.
With $\beta=0.001$ for both roles, the loss is
\begin{equation}
    \mathcal{L}_{\mathrm{GRPO}}
    = \mathcal{L}_{\mathrm{clip}}
    + \beta\,D_{\mathrm{KL}}(\pi_\theta \,\|\, \pi_{\mathrm{ref}}).
    \label{eq:supp-general-grpo}
\end{equation}

\subsection{TTE Baseline Details}
\label{sec:supp-tte}
All six baselines start from the same QuestSeg-4B Solver checkpoint and
adapt to the same target-domain image--question pairs. No ground-truth
masks or answers are used during adaptation. All baselines use frozen
SAM~2 to generate masks at evaluation. Each method
uses the same batch size and learning rate. QuestSeg-TTE runs for three
self-evolution iterations on both ReasonAff and EarthReason. On each
dataset, the baselines use the same overall training budget as QuestSeg-TTE.
For TTRL~\cite{NEURIPS2025_be690ea1}, TTRV~\cite{singh2026ttrv},
CANL~\cite{liu2026learning}, and SCOPE~\cite{wang2026beyond}, we also match the sampling and
optimization budgets.

\subsubsection{TTRL}
\label{sec:supp-ttrl}
TTRL~\cite{NEURIPS2025_be690ea1} uses agreement across repeated
predictions to construct a pseudo-label. For segmentation, we measure
agreement by mask overlap and find the largest group of mutually
consistent predictions for question $q$. Let $\mathcal{J}_q$ contain
their indices. We select the mask with the highest average overlap
within this group as its representative,
\begin{equation}
    \hat M_q = M_q^{i^*}, \quad
    i^* = \argmax_{i\in\mathcal{J}_q}
    \sum_{k\in\mathcal{J}_q}\operatorname{IoU}(M_q^i,M_q^k).
    \label{eq:supp-ttrl-mask}
\end{equation}
A response receives a reward of one if its mask agrees with $\hat M_q$
and zero otherwise.

\subsubsection{TTRV}
\label{sec:supp-ttrv}
TTRV~\cite{singh2026ttrv} uses the same sampled masks but retains
information about how often each distinct prediction occurs. We group
mutually consistent masks and assign each valid response a frequency
score equal to the fraction of all samples in its group. The reward also
includes an entropy penalty shared across responses to the same
question, so their relative scores are determined by how often the
Solver predicts each region.

\subsubsection{CANL}
\label{sec:supp-canl}
CANL~\cite{liu2026learning} anchors the update to the localization in
which the Solver is most confident. We estimate that confidence from
the mean probability of the tokens that specify the predicted boxes
and points, then use the highest-scoring valid response as the anchor.
Mask agreement with this anchor determines the training signal. For a
response with group-normalized advantage $A_i$, we retain only its
negative part, $\min(A_i,0)$, to suppress inconsistent predictions.

\subsubsection{SCOPE}
\label{sec:supp-scope}
SCOPE~\cite{wang2026beyond} allows different groups of responses to
the same question to receive different pseudo-labels. For each subgroup,
we draw votes from the shared pool of predictions and weight them using
scores derived from the generated reasoning steps. We select the
subgroup size separately for each question, balancing the proportion of
responses that receive a reward with the diversity of regions
represented by the pseudo-labels.

\subsubsection{TLM}
\label{sec:supp-tlm}
TLM~\cite{hu2025test} learns directly from the wording of the
target-domain questions. Given image $I$, the Solver predicts the
tokens of the original question $q=(q_1,\ldots,q_L)$, with fixed
instructions and formatting examples excluded from the loss. The mean
loss over the $L$ question tokens is
\begin{equation}
    \ell(I,q) = -\frac{1}{L}\sum_{t=1}^{L}
    \log p_{\theta}(q_t \mid I,q_{<t}),
    \label{eq:supp-tlm-input}
\end{equation}
where $\theta$ denotes the Solver parameters and the fixed prompt is
implicit in the conditioning. Questions with higher prediction loss
receive greater weight during adaptation, allowing the Solver to learn
from unfamiliar language without requiring a pseudo-mask.

\begin{table}[t]
  \caption{QuestSeg-4B results (\%) on RefCOCO (RCO), RefCOCO+ (RCO+), and RefCOCOg (RCOg, UMD partition).}
  \label{tab:supp-refcoco}
  \centering
  \footnotesize
  \setlength{\tabcolsep}{1pt}
  \renewcommand{\arraystretch}{1.10}
  \begin{tabular*}{\columnwidth}{@{}c@{\extracolsep{\fill}}*{8}{c}@{}}
    \toprule
    \multirow{2}{*}{\textbf{Metric}}
      & \multicolumn{3}{c}{\textbf{RCO}}
      & \multicolumn{3}{c}{\textbf{RCO+}}
      & \multicolumn{2}{c}{\textbf{RCOg}} \\
    \cmidrule(lr){2-4}\cmidrule(lr){5-7}\cmidrule(lr){8-9}
      & \textbf{val} & \textbf{testA} & \textbf{testB}
      & \textbf{val} & \textbf{testA} & \textbf{testB}
      & \textbf{val} & \textbf{test} \\
    \midrule
    gIoU & 80.66 & 83.14 & 77.55 & 77.16 & 81.52 & 71.44 & 76.85 & 77.26 \\
    cIoU & 79.24 & 82.54 & 75.59 & 74.50 & 80.24 & 67.67 & 74.95 & 75.67 \\
    \bottomrule
  \end{tabular*}
\end{table}

\begin{table}[t]
  \caption{QuestSeg-4B on the ReasonSeg test set across iterations and mask-matching gate thresholds (\%).}
  \label{tab:supp-thresholds}
  \centering
  \footnotesize
  \setlength{\tabcolsep}{1pt}
  \renewcommand{\arraystretch}{1.10}
  \begin{tabular*}{\columnwidth}{@{}c@{\extracolsep{\fill}}*{8}{c}@{}}
    \toprule
    \multirow{2}{*}{\textbf{Iteration}}
      & \multicolumn{2}{c}{\textbf{Gate 0.3}}
      & \multicolumn{2}{c}{\textbf{Gate 0.5}}
      & \multicolumn{2}{c}{\textbf{Gate 0.7}}
      & \multicolumn{2}{c}{\textbf{Gate 0.9}} \\
    \cmidrule(lr){2-3}\cmidrule(lr){4-5}\cmidrule(lr){6-7}\cmidrule(lr){8-9}
      & \textbf{gIoU} & \textbf{cIoU} & \textbf{gIoU} & \textbf{cIoU}
      & \textbf{gIoU} & \textbf{cIoU} & \textbf{gIoU} & \textbf{cIoU} \\
    \midrule
    ite1 & 67.88 & 61.16 & \textbf{69.26} & \textbf{62.28} & 67.83 & 59.94 & 67.53 & 59.91 \\
    ite2 & 69.78 & 61.43 & \textbf{70.63} & 63.17 & 69.98 & \textbf{63.19} & 67.26 & 59.89 \\
    ite3 & 69.67 & 62.90 & \textbf{71.88} & \textbf{65.46} & 69.59 & 60.03 & 68.34 & 61.59 \\
    ite4 & 70.05 & 62.49 & \textbf{72.03} & \textbf{66.02} & 70.00 & 60.02 & 69.34 & 62.24 \\
    ite5 & 70.46 & 62.73 & \textbf{72.10} & \textbf{66.30} & 70.30 & 60.59 & 68.86 & 60.45 \\
    \bottomrule
  \end{tabular*}
\end{table}

\subsubsection{TTCS}
\label{sec:supp-ttcs}
TTCS~\cite{yang2026ttcs} builds a curriculum by rephrasing a test
question around the same visual target. We check that the original
question and its variant yield consistent target masks, then use
agreement across $N$ repeated Solver predictions to estimate the
variant's difficulty. For a variant $q'$, let $\mathcal{C}_{q'}$ be
its largest group of mutually consistent masks. The difficulty component
of the Synthesizer reward is
\begin{equation}
    c_{q'} = \frac{|\mathcal{C}_{q'}|}{N}, \quad
    r_{\mathrm{diff}}(q') = \bigl(4c_{q'}(1-c_{q'})\bigr)^{1.2}.
    \label{eq:supp-ttcs-difficulty}
\end{equation}
This score favors variants with intermediate agreement, which provide
practice near the Solver's current ability. In each round, we retain at
most one such variant per original question and train the Solver on the
resulting mix, alternating updates to the Synthesizer and Solver adapters.

\subsection{Questioner and Solver Prompts}
\label{sec:supp-prompts}
\begin{figure*}[p]
  \centering
  \begin{minipage}{\textwidth}
    \centering
    \includegraphics[page=1,trim=10bp 526bp 10bp 9bp,clip,width=\linewidth]{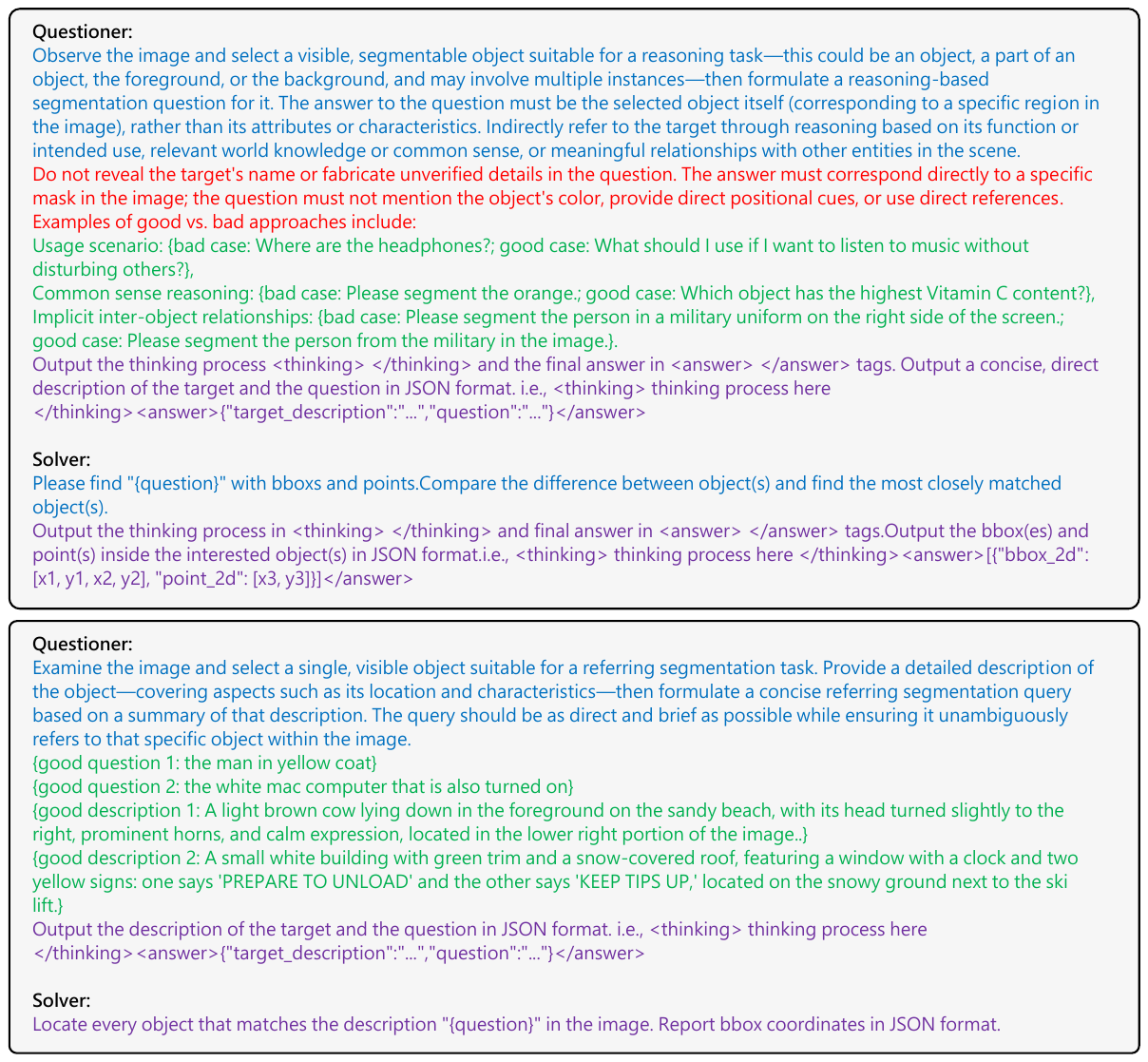}
    \caption{ReasonSeg prompts for generating and grounding an indirect question.}
    \label{fig:supp-prompts-reasonseg}
  \end{minipage}
  \par\bigskip
  \begin{minipage}{\textwidth}
    \centering
    \includegraphics[page=1,trim=10bp 276bp 10bp 318bp,clip,width=\linewidth]{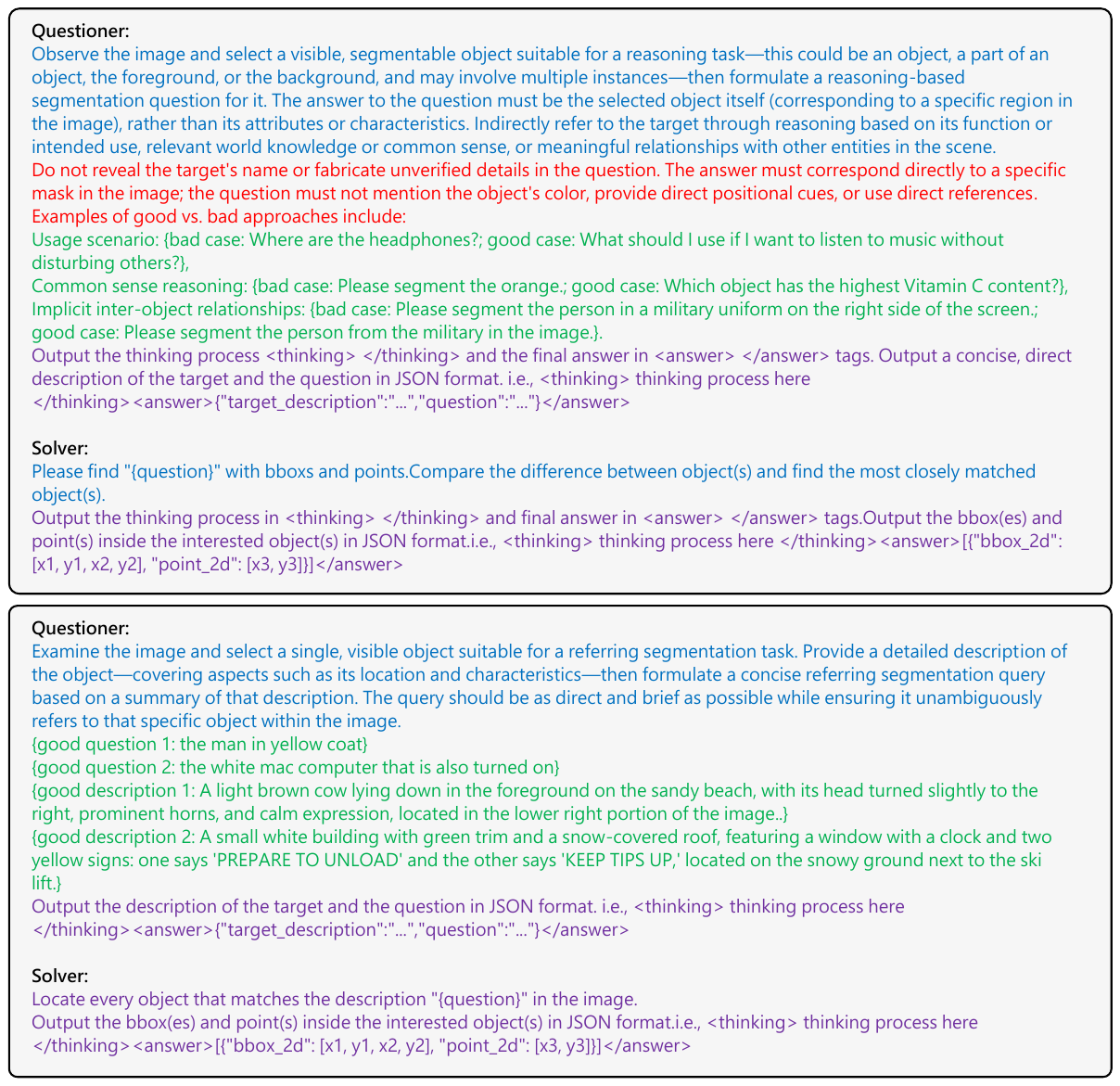}
    \caption{RefCOCO prompts for generating and grounding a referring expression.}
    \label{fig:supp-prompts-refcoco}
  \end{minipage}
\end{figure*}

For ReasonSeg, the Questioner describes a target and asks a question about
its use or its relation to other objects (\cref{fig:supp-prompts-reasonseg}).
For RefCOCO, it writes
a short expression that identifies the target directly
(\cref{fig:supp-prompts-refcoco}). During test-time evolution, EarthReason
questions refer to regions in remote-sensing images by their function
(\cref{fig:supp-prompts-earth}), while ReasonAff questions ask which
visible part of an object enables a given action
(\cref{fig:supp-prompts-aff}). The Solver passes its predictions to
SAM~2~\cite{ravi2025sam}, which converts them into pixel-level masks.

\subsection{Results Across All Eight RefCOCO Splits}
\label{sec:supp-refcoco}
Table~\ref{tab:supp-refcoco} reports gIoU and cIoU on all eight splits.
RefCOCO and RefCOCO+~\cite{kazemzadeh2014referitgame,yu2016modeling}
each have three splits (val, testA, testB).
For RefCOCOg~\cite{mao2016generation}, we use the val and test splits
of the UMD partition~\cite{nagaraja2016modeling}.
QuestSeg-4B performs well across all three benchmarks.

\subsection{Ablation of the Mask-Matching Threshold}
\label{sec:supp-thresholds}
Table~\ref{tab:supp-thresholds} compares four thresholds over five rounds
on the ReasonSeg test set. Our
default threshold of $0.5$ gives the highest gIoU in every round and the
highest cIoU in four of the five. This suggests that a moderate threshold tolerates small
boundary shifts while filtering out weak overlaps that could falsely
signal agreement.

\section{GPU Compute Time}
\label{sec:supp-gpu-time}
Table~\ref{tab:supp-round-time} shows how long each stage takes
on eight NVIDIA A800 GPUs. A full iteration takes 12.5~h for general
self-evolution and 11~h for test-time evolution.

\begin{table}[t]
  \caption{Time per iteration.}
  \label{tab:supp-round-time}
  \centering
  \small
  \setlength{\tabcolsep}{1pt}
  \renewcommand{\arraystretch}{1.10}
  \begin{tabular*}{\columnwidth}{@{}l@{\extracolsep{\fill}}cc@{}}
    \toprule
    \multicolumn{1}{@{}c}{\textbf{Stage}} & \textbf{General Self-Evolution} & \textbf{TTE} \\
    \midrule
    Questioner GRPO         & 4.5~h & 5~h \\
    Solver Data Preparation & 3~h   & 1~h \\
    Solver GRPO             & 5~h   & 5~h \\
    \bottomrule
  \end{tabular*}
\end{table}

\section{Additional Qualitative Results}
\label{sec:supp-qualitative}
\Crefrange{fig:supp-qualitative}{fig:supp-qual-earthreason} compare QuestSeg
with LISA~\cite{lai2024lisa},
Dr.~Seg~\cite{sun2026dr}, and VisionReasoner~\cite{liu2026visionreasoner}
on ReasonSeg and the RefCOCO family. We also show the results of QuestSeg-TTE on
ReasonAff and EarthReason.

On ReasonSeg, QuestSeg outperforms several larger models.
\Crefrange{fig:supp-qualitative}{fig:supp-qual-reasonseg-3} compare their
predictions with the ground-truth masks. For example, when asked what
helps a monkey balance as it moves between trees, QuestSeg traces only the
tail, while Dr.~Seg and VisionReasoner also include the torso and head.
In the camera example, the question asks what keeps the camera steady.
QuestSeg selects the tripod beneath it and leaves the camera body outside
the mask.

QuestSeg remains competitive across the RefCOCO family
(RefCOCO, RefCOCO+~\cite{kazemzadeh2014referitgame,yu2016modeling},
and RefCOCOg~\cite{mao2016generation}).
\Cref{fig:supp-qual-refcoco-1,fig:supp-qual-refcoco-2} compare its masks
with those of other methods. For ``rider on back,'' QuestSeg-4B segments
only the motorcycle passenger, while LISA's mask also covers part of the driver.

TTE improves localization on ReasonAff and EarthReason
(\cref{fig:supp-qual-tte}). QuestSeg's runway mask extends into a nearby
field before TTE but follows the runway edges afterward. On ReasonAff,
QuestSeg highlights the handle when asked where to
grip a knife and the blade when asked which part cuts an orange
(\cref{fig:supp-qual-reasonaff}).
On EarthReason, QuestSeg marks the stadium field and stands when asked
where a large concert could be held (\cref{fig:supp-qual-earthreason}).

\begin{figure*}[p]
  \centering
  \includegraphics[page=2,trim=10bp 210bp 10bp 16bp,clip,width=\textwidth]{fig/figure_supp_prompts.pdf}
  \caption{EarthReason prompts for locating regions in remote-sensing images during test-time evolution.}
  \label{fig:supp-prompts-earth}
\end{figure*}

\begin{figure*}[p]
  \centering
  \includegraphics[page=3,trim=10bp 180bp 10bp 16bp,clip,width=\textwidth]{fig/figure_supp_prompts.pdf}
  \caption{ReasonAff prompts for locating functional object parts during test-time evolution.}
  \label{fig:supp-prompts-aff}
\end{figure*}

\newcommand{\qualitativepage}[3]{%
  \begin{figure*}[p]
    \centering
    \includegraphics[page=#1,trim=10bp 135bp 11bp 15bp,clip,width=\textwidth,height=.96\textheight,keepaspectratio]{fig/figure_supp_prompts_selected.pdf}
    \caption{#2}
    \label{#3}
  \end{figure*}%
}

\qualitativepage{5}{Qualitative comparison on ReasonSeg.}{fig:supp-qualitative}
\qualitativepage{6}{Qualitative comparison on ReasonSeg.}{fig:supp-qual-reasonseg-2}
\qualitativepage{7}{Qualitative comparison on ReasonSeg.}{fig:supp-qual-reasonseg-3}
\qualitativepage{8}{Qualitative comparison on the RefCOCO family.}{fig:supp-qual-refcoco-1}
\qualitativepage{9}{Qualitative comparison on the RefCOCO family.}{fig:supp-qual-refcoco-2}
\qualitativepage{10}{Comparison before and after test-time evolution on ReasonAff and EarthReason.}{fig:supp-qual-tte}

\begin{figure*}[p]
  \centering
  \begin{minipage}{\textwidth}
    \centering
    \includegraphics[page=11,trim=23bp 520bp 23bp 9bp,clip,width=.975\linewidth]{fig/figure_supp_prompts_selected.pdf}
    \caption{QuestSeg results on ReasonAff after test-time evolution.}
    \label{fig:supp-qual-reasonaff}
  \end{minipage}
  \par\medskip
  \begin{minipage}{\textwidth}
    \centering
    \includegraphics[page=11,trim=23bp 165bp 23bp 324bp,clip,width=.975\linewidth]{fig/figure_supp_prompts_selected.pdf}
    \caption{QuestSeg results on EarthReason after test-time evolution.}
    \label{fig:supp-qual-earthreason}
  \end{minipage}
\end{figure*}

\end{document}